\documentclass[10pt,letterpaper]{article}
\usepackage{amsmath,amssymb,graphicx,booktabs,xcolor}
\usepackage{mathptmx}
\usepackage{iftex}
\ifPDFTeX
  \usepackage[T1]{fontenc}
\else
  \usepackage[no-math]{fontspec}
\fi
\usepackage{preprint}
\usepackage{tikz}
\usetikzlibrary{arrows.meta}
\definecolor{adViolet}{HTML}{483E8C}
\definecolor{adBlue}{HTML}{176AB2}
\definecolor{adOrange}{HTML}{B45227}
\definecolor{adInk}{HTML}{526575}
\definecolor{adGrid}{HTML}{C6CFD5}
\newcommand{\adFont}[1]{\fontencoding{T1}\fontfamily{phv}\fontsize{#1}{10.4}\selectfont}
\tikzset{
  ad figure/.style={x=1pt,y=1pt,font=\adFont{9},line width=.48pt,
    every node/.style={inner sep=0pt,outer sep=0pt,align=center,text=black}},
  ad flow/.style={draw=black,line width=.6pt,-{Stealth[length=4.2pt,width=3.6pt]}},
  ad frame/.style={draw=black,line width=.36pt,inner sep=0pt},
  ad tick/.style={font=\adFont{8.2}},
  ad grid/.style={draw=adGrid,line width=.4pt,dash pattern=on 2pt off 1.7pt},
  ad axis/.style={draw=black,line width=.45pt},
  ad point/.style={draw=adBlue,line width=.76pt,fill=white},
  ad square/.style={draw=adOrange,line width=.76pt,fill=white}
}

\definecolor{wsInk}{HTML}{192F43}
\definecolor{wsDim}{HTML}{475D6D}
\definecolor{wsSlate}{HTML}{73909F}
\definecolor{wsRule}{HTML}{D7E1E6}
\definecolor{wsPaper}{HTML}{F2F6F8}
\definecolor{wsSea}{HTML}{006F70}
\definecolor{wsJade}{HTML}{158B87}
\definecolor{wsMint}{HTML}{E6F4F1}
\definecolor{wsIris}{HTML}{5E4C9A}
\definecolor{wsLilac}{HTML}{F1EEFA}
\definecolor{wsAmber}{HTML}{AC5029}
\definecolor{wsSand}{HTML}{FCF0E6}
\tikzset{
  ws/.style={x=1pt,y=1pt,line join=round,line cap=round,
    font=\adFont{9},text=wsInk,every node/.style={align=center,inner sep=0pt,outer sep=0pt}},
  ws arrow/.style={draw=wsSlate,line width=1.05pt,-{Stealth[length=4.7pt,width=4.6pt]}},
  ws wire/.style={line width=1pt,draw=wsSlate},
  ws label/.style={font=\adFont{8.4},text=wsDim},
  ws note/.style={font=\adFont{8},text=wsDim},
  ws head/.style={font=\adFont{10.2}\bfseries,text=wsInk},
  ws section/.style={font=\adFont{9.5}\bfseries,text=wsInk}
}
\newcommand{\wsScene}[4]{%
  \begin{scope}[shift={(#1,#2)}]
    \path[clip,rounded corners=3pt] (-.5*#3,-.5*#3) rectangle (.5*#3,.5*#3);
    \node at (0,0) {#4};
  \end{scope}}
\newcommand{\wsCode}[3]{%
  \begin{scope}[shift={(#1,#2)},scale=#3]
    \fill[wsSea,rounded corners=3pt] (-11,-9) rectangle (11,9);
    \draw[white,line width=1.32pt] (-4.6,3)--(-7.7,0)--(-4.6,-3)
                    (4.6,3)--(7.7,0)--(4.6,-3);
    \draw[white!72!wsJade,line width=1.35pt] (1.35,4.7)--(-1.35,-4.7);
  \end{scope}}
\newcommand{\wsDelta}[4]{%
  \begin{scope}[shift={(#1,#2)},scale=#3]
    \foreach \k/\shade in {#4}{
      \pgfmathsetmacro{\dx}{4.9*mod(\k,4)-9.25}
      \pgfmathsetmacro{\dy}{5.15-4.9*int(\k/4)}
      \fill[wsIris!\shade!white,rounded corners=.7pt]
           (\dx,\dy) rectangle ++(4.1,4.1);}
  \end{scope}}
\newcommand{\wsShared}[3]{\wsDelta{#1}{#2}{#3}{0/88,1/30,2/60,3/100,4/55,5/95,6/38,7/62,8/24,9/65,10/95,11/34,12/75,13/28,14/56,15/92}}
\newcommand{\wsArm}[3]{%
  \begin{scope}[shift={(#1,#2)},scale=#3]
    \path[fill=wsInk,rounded corners=1pt] (-12,-9.7)--(-10.4,-6.4)--(-3.6,-6.4)--(-2,-9.7)--cycle;
    \draw[wsInk,line width=4.1pt] (-7,-6.7)--(-10,2.7)--(-.8,9)--(7,4);
    \draw[wsSlate,line width=1.65pt] (-7,-6.7)--(-10,2.7)--(-.8,9)--(7,4);
    \foreach \x/\y in {-10/2.7,-.8/9,7/4}{
      \fill[wsInk] (\x,\y) circle (3.05);
      \fill[white] (\x,\y) circle (1.37);}
    \draw[wsInk,line width=1.65pt] (7,2)--(7,-.9) (5.2,-6.6)--(3.3,-5)--(4,-.9)--(10,-.9)--(10.7,-5)--(8.8,-6.6);
    \fill[wsJade,rounded corners=.6pt] (5.3,-9.8) rectangle (8.7,-6.6);
  \end{scope}}
\newcommand{\wsModel}[2]{%
  \begin{scope}[shift={(#1,#2)}]
    \fill[wsInk,rounded corners=5pt] (-11,-9) rectangle (11,9);
    \fill[wsInk] (-6,-7) -- (-6,-12) -- (1,-7) --cycle;
    \draw[white!60!wsSea,line width=.9pt] (-6,4)--(-.4,0)--(-6,-4) (-.4,0)--(6,3.1) (6,-3.3)--(-.4,0);
    \foreach \x/\y in {-6/4,-6/-4,6/3.1,6/-3.3}\fill[white] (\x,\y) circle (1.48);
    \fill[white!58!wsJade] (-.4,0) circle (2.15);
  \end{scope}}
\newcommand{\wsTag}[4]{%
  \node[rounded corners=2.4pt,minimum width=14pt,minimum height=13pt,
    fill=#3,font=\adFont{8.2}\bfseries,text=white] at (#1,#2) {#4};}
\newcommand{\wsData}[3]{%
   \node[rounded corners=3pt,minimum width=38pt,minimum height=17pt,
   fill=wsMint,text=wsSea,font=\adFont{8.5}\bfseries] at (#1,#2) {#3};}
\newcommand{\wsLock}[2]{%
  \begin{scope}[shift={(#1,#2)}]
    \draw[wsDim,line width=.95pt] (-2.15,0)--(-2.15,2) arc[start angle=180,end angle=0,radius=2.15pt]--(2.15,0);
    \fill[wsDim,rounded corners=.85pt] (-3.5,-4) rectangle (3.5,1);
    \fill[white] (0,-1.3) circle (.67);
  \end{scope}}
\newcommand{\wsResult}[4]{%
  \begin{scope}[shift={(#1,#2)}]
    \ifnum#3=1
      \fill[wsSea] (0,0) circle (4.5);
      \draw[white,line width=1.02pt] (-2,0)--(-.53,-1.49)--(2.16,1.7);
      \node[anchor=west,font=\adFont{9}\bfseries,text=wsSea] at (7.6,0){#4};
    \else
      \fill[wsAmber] (0,0) circle (4.5);
      \draw[white,line width=1.1pt] (-1.55,-1.55)--(1.55,1.55) (-1.55,1.55)--(1.55,-1.55);
      \node[anchor=west,font=\adFont{9}\bfseries,text=wsAmber] at (7.6,0){#4};
    \fi
  \end{scope}}
\definecolor{wsGold}{HTML}{FFDA77}
\newcommand{\wsFocus}[4]{%
  \begin{scope}[shift={(#1,#2)}]
    \foreach \x/\y in {1/1,1/-1,-1/-1,-1/1}{
      \draw[wsGold,line width=.69pt,rounded corners=.5pt]
       ({\x*(#3-2.3)},{\y*#4})--({\x*#3},{\y*#4})--({\x*#3},{\y*(#4-2.3)});}
  \end{scope}}

\usepackage[numbers,sort&compress]{natbib}
\usepackage{hyperref}
\definecolor{cite}{HTML}{155647}
\definecolor{link}{HTML}{1E446F}
\hypersetup{colorlinks=true,citecolor=cite,linkcolor=link,urlcolor=link,
 pdftitle={WSP4VLA: Cross-Task Generalization in Weight Space Programming for Vision-Language-Action Models},
 pdfauthor={Hankyeol Kim, Jinwoo Park, Woojun Lee, Jaeik Park, and Pilsung Kang}}
\makeatletter
\newcommand{\tableinputs}{\let\input\@@input}
\makeatother

\newcommand{\lead}[1]{\textbf{#1.}\enspace}
\newcommand{\pp}[1]{\mbox{\(#1\)\,pp}}
\newcounter{takeaway}
\newcommand{\takeaway}[1]{%
  \par\stepcounter{takeaway}\noindent
  \begin{tikzpicture}
    \node[draw=cite!62!white,fill=cite!7!white,line width=.55pt,
          rounded corners=4pt,inner sep=7pt,outer sep=0pt,align=flush left,
          text width=\dimexpr\linewidth-14.55pt\relax]{\textit{Takeaway~\thetakeaway.}\enspace#1};
  \end{tikzpicture}\par}

\newcommand{\norm}[1]{\lVert #1\rVert_{\mathrm F}}
\title{WSP4VLA: Cross-Task Generalization in\\Weight Space Programming for Vision-Language-Action Models}
\author{%
  \textbf{Hankyeol Kim}\qquad
  \textbf{Jinwoo Park}\qquad
  \textbf{Woojun Lee}\qquad
  \textbf{Jaeik Park}\qquad
  \textbf{Pilsung Kang}\textsuperscript{\textdagger}\\[4pt]
  \href{https://dsba.snu.ac.kr/}{DSBA Lab}, Department of Industrial Engineering, Seoul National University\\
  Seoul, Republic of Korea\\[2pt]
  {\small\ttfamily\{hankyeol, jinwoo\_park, woojun\_lee, jaeiksan, pilsung\_kang\}@snu.ac.kr}\\[4pt]
  {\small\textdagger\ Corresponding author}}
\date{}
\begin{document}
\maketitle
\begin{abstract}
In Weight Space Programming, a large language model writes a program that computes a weight update. To assess the potential of this approach for efficient and stable robot learning, we test how well edits transfer across tasks and which skills the robot retains. We study a program that edits one visual projection in a vision-language-action policy. It uses the projection's original output on a clean image as the target for a perturbed image of the same state. Our experiments with SmolVLA and X-VLA on LIBERO and Meta-World distinguish reuse of the editing rule from reuse of the update itself. Under camera rotation, SmolVLA succeeds in 59.6\% of trials before editing and 58.0\% with an update from other tasks. Running the same program on each task's images raises success to 77.7\%. With one joint edit per visual change, success rises in seven of eight settings on tasks that supply no calibration images. In three of those seven, success falls on clean images. Under blur, however, one X-VLA edit restores 21 of 32 lost successes and retains all 32 successes on clean images. A shared update can thus reduce the need for task-specific observations, but its value depends on which skills the robot retains.
\end{abstract}

{\centering\parskip=0pt\fontsize{9}{12}\selectfont
 \vspace{10pt}%
 \href{https://dsba-lab.github.io/WSP4VLA/}{%
   \raisebox{-1.9pt}{\includegraphics[height=9.5pt]{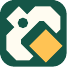}}%
   \hspace{3.5pt}\textbf{WSP4VLA Project Page}}\par}
\vspace{13pt}

\section{Introduction}\label{sec:intro}

A single vision-language-action (VLA) policy lets a robot switch tasks as the instruction changes~\citep{smol,xvla}. Many tasks draw on the same skills. To place a book in any slot of an organizer, for example, the robot must first locate and grasp it. If the robot consistently reaches past the book, the same error can disrupt several tasks.

Recently, \emph{Weight Space Programming} (WSP) has emerged as another approach to model adaptation~\mbox{\citep{sparks,weightcode}}. In WSP, a large language model (LLM) writes code to edit a neural network's weights. For instance, \citet{patch} use WSP to correct calibration errors in simulated grasping. The code specifies how to compute a weight update, making both the rule and the update itself available for reuse. To understand when WSP can support efficient and stable robot learning, we examine transfer and retention.

WeightCode~\citep{weightcode} finds that editing programs transfer more reliably than weight updates between independently trained vision transformers. ALTER~\citep{alter} reuses a program across VLA tasks to reduce forgetting after fine-tuning. Our central question is what transfers across tasks when an LLM edits a VLA policy. The same program may need images from each new task to compute a fresh update. If the update itself transfers, the edit requires no images from the new task.

\begin{figure}[htbp]
\centering
\input{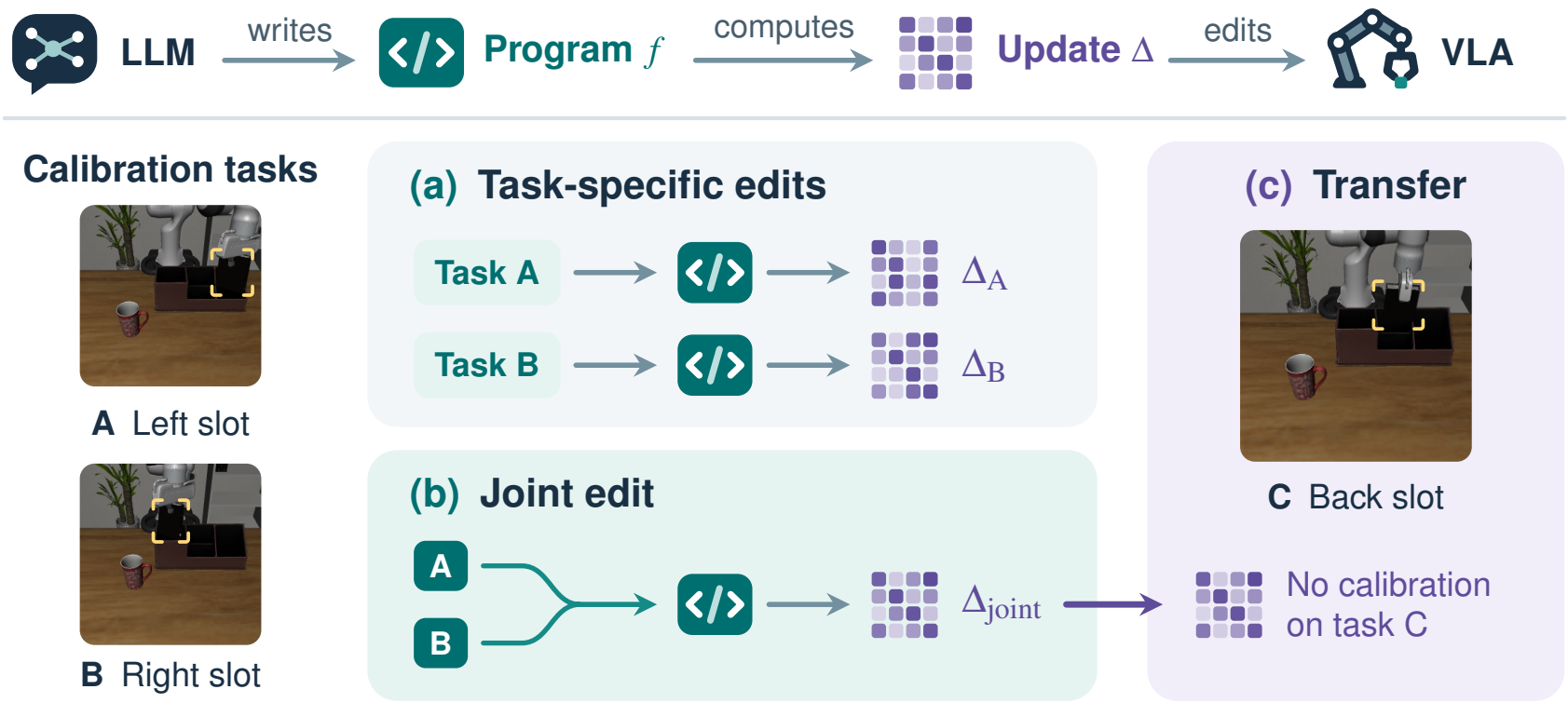}
\caption{Reusing an editing program and its weight update. The robot places a book (gold brackets) in a desk organizer. The left slot in the instruction appears on the right in this view. (a) The program computes a separate update for each of 32 LIBERO-90 tasks, including A and B. (b) A joint edit pools the same images across tasks to compute one update. (c) The robot applies this update unchanged to task C, which supplies no calibration images.}\label{fig:deployment}
\end{figure}

Several tasks can supply images for a single edit. We use a program that an LLM writes for SmolVLA~\citep{smol} to compare separate updates with a \emph{joint edit} that pools the same observations, or \emph{calibration data}, across tasks. We then test the joint edit on tasks that supply no images (Figure~\ref{fig:deployment}).

Changes in visual input can disrupt familiar skills. Blur, for example, can make the robot miss a book it normally grasps. We evaluate SmolVLA and X-VLA~\citep{xvla} on LIBERO~\citep{libero} and Meta-World~\citep{metaworld} under blur, shadows, occlusions, image translations and camera rotations. We reserve new initial states for evaluation and test each policy from the same states with and without each change.

Under blur, one X-VLA edit illustrates both transfer and retention. We compute the update using images from 32 LIBERO-90 tasks and apply it unchanged to 16 other tasks. On these tasks, the edit restores 21 of 32 successes lost to blur and preserves all 32 successes on clean images.

We summarize our main contributions below.
\begin{itemize}
\item \lead{Cross-task transfer of editing knowledge}Under camera rotation, SmolVLA's success rate on twelve LIBERO tasks is 59.6\% before editing, 58.0\% with one update from three other tasks and 77.7\% with an update from each task's own observations.

\item \lead{Joint weight editing for multiple tasks}We compare one joint edit with separate edits on the same observations. The joint edit solves more trials for X-VLA under blur and fewer for SmolVLA when we pool both tasks and visual changes on Meta-World.

\item \lead{Generalization and skill retention}On tasks outside the calibration set, success on perturbed images rises in seven of eight settings. In three of those seven, success on clean images falls. We track individual trials to identify which successes the edited policy retains.
\end{itemize}

\section{Related Work}\label{sec:related}

\paragraph{Weight Space Programming.}
\citet{sparks} introduce WSP, in which an LLM reads and modifies a neural network's weights directly. The LLM can write a program that specifies which weights to change and by how much. In VLA policies, such programs can correct errors in motion or instruction following. For example, an edit can compensate for a miscalibrated robot arm~\citep{patch} or make the gripper descend when it stalls above an object~\citep{coelho2026targeted}. \citet{debug} edit token embeddings to help a robot follow different phrasings of the same instruction. ALTER~\citep{alter} uses WSP to reduce forgetting when a VLA learns a new task through fine-tuning.

\filbreak
\paragraph{Cross-task generalization in VLA policies.}
ALTER reuses one editing program across tasks, applying it to each task's fine-tuning update. When tasks share a skill, a single edit may improve performance on several of them. For example, \citet{closed} correct a policy's interpretation of an instruction to put a cube and a banana in a bowl. They test the same weights on 15 other tasks. Success rates rise on two of them, one in which the robot picks up eyeglasses and another in which it places a cube to the left of a bowl. When a change in visual input causes a failure, we compare reusing an update from other tasks with running the same program on the target task's observations.

\paragraph{Joint editing and skill retention in VLA policies.}
Even when each task supplies observations, the robot may need only one policy. MergeVLA~\citep{merge} combines models trained on different tasks and uses the first observation to select task-specific modules. Our joint edit pools observations across tasks to compute a single update. We compare joint and separate edits on the same observations to measure the effect of sharing weights. An edit to a shared policy can also disrupt existing skills. On LIBERO, \citet{wang2026suppression} find that suppressing one skill can impair others. We examine a related risk across visual conditions. From the same initial state, we test whether the edit restores success with altered images and preserves it with the original images.

\section{Method}\label{sec:edit}

\subsection{The editing program and its output}

In Figure~\ref{fig:deployment}, the robot grasps the same book to place it in the left slot (task A) or the right slot (task B). Suppose we apply Gaussian blur to the scene image before passing it to the policy. The blurred outline can make the book harder to locate, causing the robot to reach past it in either task.

The editing program \(f\) takes the original weights \(W\) of one layer and calibration observations \(\mathcal{D}\). It computes an update \(\Delta=f(W,\mathcal{D})\). The robot then uses \(W+\Delta\) in that layer. Running the program separately on tasks A and B gives the robot two sets of weights. Our joint edit uses observations from both tasks to compute one update.

\lead{Design of the editing program}
In six independent sessions, we ask GPT-6.3-Astra to improve SmolVLA~\citep{smol} when the camera viewpoint changes. We provide instructions in English, access to the policy weights, pairs of images from the original and shifted viewpoints, and trial results for three tasks. The instructions include a regularized least-squares example for a different problem (Appendix~\ref{sec:program-design}). The LLM chooses which weights to edit and writes the code to change them.

After reviewing the development logs and before testing transfer, we select the first available candidate from the first session. In this program, the LLM edits only the weight matrix of the linear projection in SmolVLA's visual connector. This layer maps \(12{,}288\) visual features to a \(960\)-dimensional token that the policy uses to predict actions. The program adjusts the weights to bring the outputs on perturbed images closer to the original outputs on clean images. On the original development images, our implementation reproduces the stored update entry by entry.

The original program already pools images from the three development tasks. We adapt it to work with different sets of tasks and apply the same rule to a second model. In X-VLA~\citep{xvla}, we edit the image projection, which maps \(2{,}048\) features to a \(1{,}024\)-dimensional token. In both models, the projection matrix \(W\in\mathbb{R}^{m\times d}\) has one row per output and one column per input. Each update uses the model's own features and weights. All other parameters stay fixed.

\subsection{Editing the visual projection}

\lead{Paired images of the same state}
Consider a robot reaching for the handle of a half-open drawer. Blurring the image makes the handle harder to see without changing where the robot needs to reach. If we pair this blurred image with a clear image of the closed drawer, the two images differ in both sharpness and handle position.

\begin{figure}[!ht]
\centering
\input{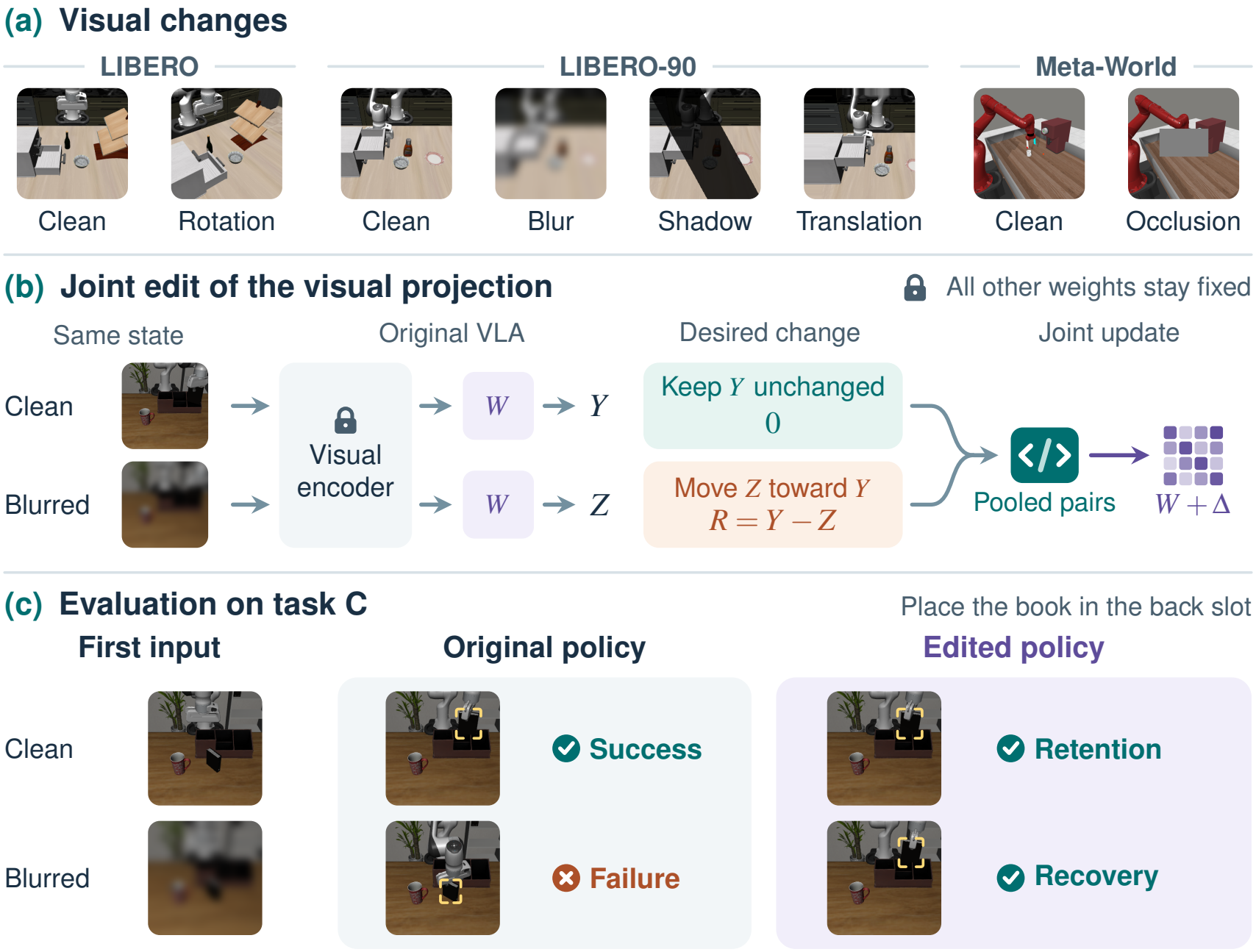}
\caption{From calibration images to robot behavior. (a) Each group shows the same physical state under different visual conditions. (b) The program pools image pairs across tasks and edits only the projection \(W\). It aims to move the output \(Z\) for a blurred image toward the clean output \(Y\) while preserving the response to the clean image. (c) X-VLA starts from the same state in four trials. The first column shows the initial scene input. The other columns show the robot at step 90 and report each trial's final outcome. In the bottom row, the simulator views show the book clearly, while the policy receives blurred images throughout the trial.}\label{fig:method}
\end{figure}

We therefore pair each perturbed image with a clean image of the same physical state. With the robot and objects in the same positions, the difference in projection outputs reflects the change in visual input. The original projection's output on the clean image gives us a target for the edit without requiring an expert to label the correct action. Figure~\ref{fig:method} shows how the program uses these pairs and how we evaluate the edited policy.

\lead{From images to a correction}
For each image, the projection receives a grid of visual feature vectors. We stack these vectors from the perturbed images as rows of \(X\). Each row of \(Y\) contains the original projection's output at the corresponding position in the clean image. We always compare the same grid positions, even when a camera rotation moves an object across the grid.

The original projection produces \(Z=XW^\top\) on the perturbed images. The difference \(R=Y-Z\) tells us how much each output needs to change to reach its clean target. To relate this change in \emph{outputs} to a change in \emph{weights}, consider adding an update \(D\) to \(W\). The new outputs are
\[
 X(W+D)^\top = \underbrace{XW^\top}_{\text{original output}} \;+\;
                 \underbrace{XD^\top}_{\text{change from the edit}} .
\]
We seek a single update \(D\) that brings \(XD^\top\) close to \(R\) across all pairs.

\lead{Preserving the response to clean images}
The edited projection should preserve the original outputs on clean images. Each clean image in a calibration pair therefore serves two purposes. First, its projection outputs supply the targets in \(Y\) for the perturbed image. Second, its input features form rows of a reference matrix \(K\). For these inputs, the desired output change is zero.

On LIBERO, \(K\) also includes features from the wrist camera. We add features from both cameras for 54 reference observations across four tasks. These observations vary in lighting or background texture. None of the four tasks shares an instruction with a test task. On Meta-World, \(K\) contains only inputs from clean scene images.

\lead{Fitting the correction}
A correction that works well on perturbed images can also alter the response to clean images. The objective in Eq.~\eqref{eq:objective} penalizes both the error \(XD^\top-R\) on perturbed inputs and the change \(KD^\top\) on reference inputs. We call the second penalty the \emph{protection term}. A third term, the \emph{ridge penalty}, favors smaller weight updates when several choices of \(D\) fit the images about equally well.

A single clean frame can have \(q\) perturbed versions. For example, we can blur one copy and add a shadow to another. We average the correction error over these versions to keep its weight relative to the two penalties fixed. We set \(q=1\) for a single visual change and for camera rotations, where each angle has its own trajectories.

For fixed inputs \(X\) and \(K\), we write \(\Delta(R)\) for the update that minimizes the sum of these three terms. Each squared Frobenius norm \(\norm{\cdot}^2\) sums the squared entries of a matrix.
\begin{equation}
 \Delta(R) = \arg\min_D\
 \underbrace{\frac{1}{q}\norm{XD^\top-R}^2}_{\text{correction error}}
 +\underbrace{2\norm{KD^\top}^2}_{\text{protection term}}
 +\underbrace{\lambda\norm{D}^2}_{\text{ridge penalty}} .
 \label{eq:objective}
\end{equation}
The program assigns a coefficient of \(2\) to the protection term. Section~\ref{sec:retention} tests whether limiting changes in the projection outputs also preserves the robot's behavior. The coefficient \(\lambda\) controls how strongly the program penalizes large weight updates. We set it to the square of the median norm of the input vectors from perturbed scene images. On LIBERO, we include the additional reference scene vectors in this median, counting each \(q\) times.

Equation~\eqref{eq:objective} is a ridge regression. We can solve it directly because the projection outputs depend linearly on the weights. The matrix \(H\) below depends only on the inputs and penalty coefficients. The product \(X^\top R\) relates each input feature to the desired changes in the outputs. With \(I_d\) denoting the \(d\times d\) identity matrix, the solution is
\begin{equation}
 H = X^\top X/q+2K^\top K+\lambda I_d,\qquad
 \Delta(R)^\top = H^{-1}X^\top R/q .
 \label{eq:solve}
\end{equation}
We compute the update by solving the linear system with a Cholesky factorization of \(H\).

\subsection{Joint weight editing across tasks}

In our experiments, each edit starts from the model's original checkpoint. Figure~\ref{fig:deployment}(a) shows two independent \emph{task-specific edits}, one for task A and one for task B. For the \emph{joint edit} in Figure~\ref{fig:deployment}(b), we stack the same inputs and desired corrections from both tasks. The two products involving \(X\) in Eq.~\eqref{eq:solve} then become sums over tasks.
\begin{equation}
 X^\top X = X_A^\top X_A + X_B^\top X_B,\qquad
 X^\top R = X_A^\top R_A + X_B^\top R_B .
 \label{eq:pool}
\end{equation}
We also pool the reference tokens in \(K\), counting shared observations once. Together with the sums in Eq.~\eqref{eq:pool}, these tokens determine a single update. Averaging separate edits generally gives a different result because each task has its own matrix \(H\).

Figure~\ref{fig:deployment}(c) shows transfer to a task that supplies no calibration images. We compute a \emph{source edit} on other tasks and apply it unchanged to the new task.

\section{Experimental Setup}\label{sec:design}

Table~\ref{tab:design} outlines three comparisons. First, we compare copying an update from other tasks with running the program on each test task's images. Next, we hold the images fixed and compare separate policies with one shared policy. Finally, we test transfer to tasks that supply no images for the edit, with and without advance knowledge of the visual change.

\begin{table}[htbp]
\tableinputs
\centering\small
\setlength{\tabcolsep}{3pt}
\caption{Calibration tasks supply the image pairs for editing. Source tasks supply pairs for edits that we test on other tasks. The final column counts the sets of weights available to the robot.}\label{tab:design}
\begin{tabular*}{\linewidth}{@{\extracolsep{\fill}}llllr@{}}
\toprule
Experiment & Benchmark & Calibration tasks & Test tasks & Policies\\\midrule
Program reuse (\ref{sec:program}) & LIBERO & 3 source or 12 test & 12 & 1 or 12 \\
\addlinespace[3pt]
Joint editing (\ref{sec:joint}) & LIBERO-90 & 32 test & Same 32 & 32 or 1 \\
 & Meta-World & 16 test & Same 16 & 32 or 1 \\
\addlinespace[3pt]
Known change (\ref{sec:heldout}) & LIBERO-90 & 32 source & 16 other tasks & 1 per change \\
 & Meta-World & 16 source & 26 other tasks & 1 per change \\
\addlinespace[3pt]
Multiple changes (\ref{sec:source}) & LIBERO-90 & 8 source & 32 other tasks & 3 or 1 \\
 & Meta-World & 8 source & 16 other tasks & 2 or 1 \\

\bottomrule
\end{tabular*}
\end{table}

\subsection{Policies, tasks and visual changes}

The \emph{initial state} of each trial specifies the poses of the robot and the objects. We change only what the robot sees and evaluate all test states, including those where the original policy fails on clean images or succeeds despite the change. Appendix~\ref{sec:implementation} lists checkpoints and evaluation settings.

\lead{Camera rotation}
We test program transfer with SmolVLA on twelve LIBERO~\citep{libero} tasks, three each from the Spatial, Object, Goal and Long suites. Following LIBERO-Plus~\citep{plus}, we rotate the scene camera by \(\pm20^\circ\) and \(\pm35^\circ\). The wrist camera stays fixed relative to the gripper.

For each task and camera angle, we run the original policy from two initial states. Each run produces one trajectory, a sequence of observations and actions. We record \(12\times4\times2=96\) trajectories in total.

To obtain a second view of the same scene, we return the camera to its original position and replay the recorded actions from the same initial state. We sample up to eight steps along each trajectory. Before pairing the two scene images at each step, we verify that the robot state vectors match entry by entry and the wrist camera images match pixel by pixel. We collect eight pairs from each of 95 trajectories and seven from one shorter trajectory, for a total of 767 pairs.

\lead{Image perturbations with a fixed camera}
Even with a fixed camera, an object can become harder to see or appear in a different location. We test both effects by modifying the scene image directly. We specify the changes on a \(256\times256\) grid and scale them to the image resolution.

We vary visibility in three ways. Gaussian blur softens object boundaries (\(41\times41\) kernel, \(\sigma=9\) pixels). A simulated shadow dims a diagonal band to 18\% of its original intensity. A gray rectangle occludes a region of \(64\times112\) pixels. To change where objects appear, we shift the image 40 pixels right and 16 down, extending the border pixels to fill the gaps.

For calibration, we apply each change to copies of frames from one SmolVLA trajectory per task. SmolVLA and X-VLA use the same images on LIBERO-90. On Meta-World~\citep{metaworld}, we use a separate SmolVLA checkpoint. At test time, each policy acts on its own observations. The change stays fixed throughout the trial, and the robot receives no clean copy of the perturbed image.

\subsection{Calibration and test tasks}\label{sec:split}

Under camera rotation, three tasks supply images for the source edit (Section~\ref{sec:edit}) and the twelve test tasks supply images for their own edits. On LIBERO-90 and Meta-World, separate and joint edits use the same images. Calibration and evaluation always use different initial states.

In Sections~\ref{sec:heldout}--\ref{sec:source}, we test transfer to \emph{tasks outside the calibration set}. These tasks supply no images for the update we evaluate. For example, we compute an update from 32 LIBERO-90 tasks and test it on 16 others. In the final experiment, eight other tasks supply images for a new update and the original 32 serve as test tasks. Test tasks can share scenes or skills with calibration tasks and may appear in pretraining or earlier evaluations.

\lead{Scope of the comparisons}
Earlier results guide our choice of tasks and visual changes for joint editing. On eight LIBERO source tasks (Section~\ref{sec:source}), we also compare noise, low light with noise, and translation. Translation disrupts X-VLA the most, eliminating ten of 15 clean successes. We therefore include translation in the transfer tests for both models. These comparisons are exploratory.

\subsection{Recovery and retention in closed-loop evaluation}

In each trial, the robot and objects start in the same positions and orientations for every method. Both SmolVLA and X-VLA sample random noise when planning an action sequence. This noise can lead the same policy to choose different actions from the same initial state. Within each model, we set the same random seed for all methods so they draw the same noise at each planning step. Each policy chooses its own actions. A trial succeeds if the robot completes the task within the step limit.

A \emph{gain} occurs when the edited policy succeeds where the original policy fails under the same visual condition. A \emph{loss} is the reverse. A gain under a perturbation counts as a \emph{recovery} if the original policy succeeds from the same initial state with clean images. Suppose the original policy fails to grasp a cup in two trials with blurred images and the edited policy succeeds in both. If the original policy succeeds with clean images only on the first trial, the edit yields two gains and one recovery.

\emph{Retention} measures how many of the original policy's successes on clean images the edited policy preserves. We track individual trials because a policy can lose some successes and gain others without changing its overall success rate.

The edited policy can have the same success rate on clean and perturbed images yet succeed from entirely different initial states. After examining the two rates, we add an exploratory analysis (Figure~\ref{fig:retention}). We count the initial states from which the policy succeeds under both conditions.

\lead{Success rates and uncertainty}
We report success rates as percentages (\%) and differences in percentage points (pp). Appendix~\ref{sec:intervals} gives 95\% confidence intervals (CIs) for paired differences.

Each CI spans the 2.5th to 97.5th percentiles of 20,000 paired bootstrap samples. For rotation, we resample tasks within suites (Section~\ref{sec:program}) or across suites (Appendix~\ref{sec:calrot}), then states within tasks. We keep each state's angles and seeds together. For a fixed camera, we resample whole tasks. The CIs exclude variation across LLM sessions and uncertainty from experiment selection.

\section{Results and Analysis}\label{sec:results}

\subsection{Transfer of the editing program across tasks}\label{sec:program}

The three development tasks in Section~\ref{sec:edit} require the robot to push a plate toward a stove, place milk in a basket or place pudding in a basket. Together, they supply 158 image pairs for one source edit to SmolVLA. We apply this update unchanged to twelve new LIBERO tasks. We then test the same program on those tasks by recomputing the update from each task's own images.

The task-specific edits use the 767 pairs in Section~\ref{sec:design}. Each task contributes pairs from all four test angles to its own update. We evaluate every method at all four test angles and at the original viewpoint. Ten new initial states per task and two policy noise seeds per state give 960 trials under rotation and 240 at the original viewpoint. SmolVLA replans every ten actions.

\begin{table}[htbp]
\tableinputs
\centering\small
\caption{SmolVLA on twelve LIBERO tasks. Angle-matched transfer uses an update from another task at the same four camera angles. The last two rows use identical image pairs and differ only in the penalty coefficients in Eq.~\eqref{eq:objective}.}\label{tab:program}
\begin{tabular*}{\linewidth}{@{\extracolsep{\fill}}llrrr@{}}
\toprule
& & \multicolumn{2}{c}{Rotated view} & Clean view\\
\cmidrule(lr){3-4}\cmidrule(l){5-5}
Policy & Calibration data & Solved /960 & Rate & Solved /240\\\midrule
Original policy & None & 572 & 59.6\% & 205 \\
Source edit & Three source tasks & 557 & 58.0\% & 193 \\
Angle-matched transfer & Another test task & 527 & 54.9\% & 209 \\
Task-specific edit & Target task & 746 & 77.7\% & 217 \\
Modified penalties & Target task & 755 & 78.6\% & 213 \\

\bottomrule
\end{tabular*}
\end{table}

\lead{Transfer of the program and its update}
Under rotation, the original SmolVLA succeeds in \(59.6\%\) of trials. Applying the source edit yields \(58.0\%\) (Table~\ref{tab:program}). Running the program on each task's own images raises the success rate to \(77.7\%\), a gain of \pp{18.1} over the original policy. At the original viewpoint, the task-specific edits gain 20 successes and lose eight.

Compared with the source edit, the task-specific edits turn 255 failures into successes and 66 successes into failures under rotation. The net gain is 189 successes in 960 trials, or \pp{19.7}. The three tasks in the Object suite account for 131 of these 189 successes.

\lead{Matching the camera angles}
The camera angles in the development images differ from those used at test time. This mismatch could explain why the source edit fails to improve performance. To test that possibility, we transfer updates between tasks within each suite while keeping the camera angles fixed. In each suite of three tasks, task B receives the update from task A, task C receives the update from task B and task A receives the update from task C. Even with matching angles, these policies solve 527 of 960 trials, compared with 746 when each task supplies its own images.

\lead{Sensitivity to the penalty coefficients}
To test the LLM's choice of penalties, we edit the same visual projection using the same image pairs. Its original outputs on clean images remain the targets. Only the two penalty coefficients in Eq.~\eqref{eq:objective} change. We reduce the weight on the protection term from 2 to 1 and set the ridge coefficient to \(\lambda=\operatorname{tr}(X^\top X)/d\), the mean squared norm of the columns of \(X\).

With these coefficients, SmolVLA reaches \(78.6\%\) success. The difference in success rates (original rule minus modified rule) is \pp{-0.9} (Table~\ref{tab:intervals}). Both improve performance on new tasks, with no clear advantage for the coefficients the LLM selects.

\subsection{Task-specific and joint weight editing}\label{sec:joint}

In Section~\ref{sec:program}, each task supplies images for its own edit. The gain alone cannot tell us whether each task also needs its own policy. We therefore compare 32 separate updates with one joint update on the same calibration images.

\lead{Sharing weights across tasks}
For X-VLA, we apply blur to eight frames from each of 32 LIBERO-90 tasks. Each task-specific edit uses eight pairs. The joint edit uses all 256 pairs. We evaluate both approaches from two initial states per task. X-VLA replans every 30 actions.

\begin{table}[htbp]
\tableinputs
\centering\small
\setlength{\tabcolsep}{3.1pt}
\caption{Separate and joint edits on the same calibration images. Gains and losses compare each edit with the original policy on perturbed images. Recoveries are gains that restore a clean success. On Meta-World, both task-specific policies for a task face the same clean states, giving 96 outcomes from 48 initial states.}\label{tab:deployment}
\begin{tabular*}{\linewidth}{@{\extracolsep{\fill}}lrrrrrr@{}}
\toprule
Edit & Policies & Perturbed & Gains & Recovered & Losses & Clean\\\midrule
\multicolumn{7}{l}{\emph{X-VLA on LIBERO-90, blur}}\\
Original policy & 1 & 8/64 & 0 & 0 & 0 & 62/64 (96.9\%) \\
Task-specific & 32 & 44/64 & 37 & 37 & 1 & 62/64 (96.9\%) \\
Joint & 1 & 50/64 & 42 & 41 & 0 & 63/64 (98.4\%) \\
\addlinespace[3pt]
\multicolumn{7}{l}{\emph{SmolVLA on Meta-World, shadow and occlusion}}\\
Original policy & 1 & 20/96 & 0 & 0 & 0 & 31/48 (64.6\%) \\
Task-specific & 32 & 46/96 & 27 & 23 & 1 & 58/96 (60.4\%) \\
Joint & 1 & 29/96 & 17 & 15 & 8 & 30/48 (62.5\%) \\

\bottomrule
\end{tabular*}
\end{table}

Under blur, X-VLA solves eight of 64 trials before editing, 44 with separate edits and 50 with the joint edit (Table~\ref{tab:deployment}). The joint edit preserves all eight successes and recovers 41 of the 54 lost to blur. It also solves one trial that the original policy fails on clean images. The success rate is \pp{9.4} higher with the joint edit than with separate edits, though the CI also allows a modest decline (Table~\ref{tab:intervals}). On clean images, it loses one success and gains two.

\lead{Sharing weights across tasks and visual changes}
On Meta-World, we collect six to eight frames from each of 16 tasks. We add a shadow to one copy of each frame and an occlusion to another. The 125 frames yield 250 pairs for SmolVLA. Separate editing gives each task two policies, one for each visual change. The joint edit uses all 250 pairs to produce one policy. We test both changes from the same three initial states per task. SmolVLA replans every 50 actions.

The original policy solves 20 of 96 perturbed trials, separate edits solve 46 and the joint edit solves 29. Three trials favor the joint edit and 20 favor separate edits. The joint edit trails separate edits by \pp{17.7}. With six new initial states per task, the gap narrows. The original policy solves 33 of 192 trials, separate edits solve 85 and the same joint edit solves 71. Here sharing spans both tasks and visual changes, so the loss cannot be attributed to sharing across tasks alone.

\takeaway{The LLM's editing rule can transfer to new tasks even when copying a weight update yields no gain. The rule also transfers from SmolVLA to X-VLA when we compute a fresh update from X-VLA's own visual features.}

\lead{Variation in the correction across frames}
Even with a fixed update \(\Delta\), the correction \(x\Delta^\top\) can vary as the visual features \(x\) change. To test whether this variation helps, we average the desired corrections in \(R\) at each token position across frames of the same task and perturbation. We then recompute the task-specific edits (Appendix~\ref{sec:matches}). Averaging reduces X-VLA's successes under blur from 44 to 35 of 64 trials. On Meta-World, SmolVLA's successes fall from 46 to 35 of 96.

\lead{Limits of task-specific editing}
Images from the test task do not guarantee an improvement. In a separate evaluation on 18 other Meta-World tasks, the original policy solves four of 108 perturbed trials. The task-specific edits lose three of these successes and gain two, for a total of three. Only one gain recovers a success lost to the perturbation.

\subsection{Generalization beyond the calibration tasks}\label{sec:heldout}

Under blur, the joint edit for X-VLA recovers 41 of 54 lost successes on the 32 tasks that supply calibration images (Section~\ref{sec:joint}). We now test the same policy on clean and blurred images from 16 other LIBERO-90 tasks. None of these tasks supplies images for the edit.

We test each of these 16 tasks from two initial states. The original X-VLA succeeds from all 32 states with clean images and fails from all 32 under blur. The edit recovers 21 of the 32 lost successes across 13 tasks, raising the success rate under blur by \pp{65.6}. It preserves all 32 successes on clean images. Eleven of the 16 tasks share a scene with a calibration task. On the five tasks in other scenes, the policy recovers five of ten successes.

\lead{Other models and visual changes}
To test how often this pattern holds, we repeat the experiment for each model and visual change in Table~\ref{tab:heldout}. Each combination has its own \emph{protected edit}, computed with all three terms of Eq.~\eqref{eq:objective}. We select the policy for the known change and use it on every test task. Both LIBERO-90 models use the same 32 calibration tasks and 16 test tasks. On Meta-World, the 16 tasks in Section~\ref{sec:joint} supply calibration images for tests on 26 other tasks. We use two initial states per test task on both benchmarks.

\begin{table}[htbp]
\tableinputs
\centering\small
\setlength{\tabcolsep}{2pt}
\caption{Successes on tasks outside the calibration set. We compare the original policy with the protected edit and two alternatives (Section~\ref{sec:retention}). Within each row, each method uses the same weights and image correction, if any, on clean and perturbed inputs. For both models under blur, we evaluate the two alternatives in follow-ups on the same initial states.}\label{tab:heldout}
\begin{tabular*}{\linewidth}{@{\extracolsep{\fill}}lrrrrrrrr@{}}
\toprule
&\multicolumn{4}{c}{Perturbed input}&\multicolumn{4}{c}{Clean input}\\
\cmidrule(lr){2-5}\cmidrule(l){6-9}
Condition & \shortstack[r]{Original\\policy} & \shortstack[r]{Protected\\edit} & \shortstack[r]{Edit without\\protection} & \shortstack[r]{Image\\correction} & \shortstack[r]{Original\\policy} & \shortstack[r]{Protected\\edit} & \shortstack[r]{Edit without\\protection} & \shortstack[r]{Image\\correction}\\\midrule
\multicolumn{9}{l}{\emph{X-VLA on LIBERO-90 (32 trials per condition)}}\\
Blur & 0 & 21 & 18 & 0 & 32 & 32 & 28 & 32 \\
Shadow & 30 & 31 & 31 & 32 & 32 & 32 & 32 & 31 \\
Translation & 13 & 15 & 29 & 30 & 32 & 32 & 10 & 6 \\
\addlinespace[3pt]
\multicolumn{9}{l}{\emph{SmolVLA on LIBERO-90 (32 trials per condition)}}\\
Blur & 5 & 10 & 2 & 6 & 11 & 10 & 4 & 11 \\
Shadow & 7 & 9 & 9 & 6 & 11 & 9 & 5 & 6 \\
Translation & 14 & 8 & 9 & 8 & 11 & 11 & 6 & 8 \\
\addlinespace[3pt]
\multicolumn{9}{l}{\emph{SmolVLA on Meta-World (52 trials per condition)}}\\
Shadow & 8 & 14 & 12 & 15 & 24 & 24 & 10 & 19 \\
Occlusion & 9 & 15 & 13 & 10 & 24 & 21 & 17 & 23 \\

\bottomrule
\end{tabular*}
\end{table}

\takeaway{A joint weight update can improve performance on tasks that supply no calibration images. With one protected edit per known visual change, success on perturbed images rises in seven of eight settings.}

In three of these seven settings, success falls on clean images. Each setting combines a model, a benchmark and a visual change. Some share tasks and initial states, so these counts are descriptive. For X-VLA, the increase ranges from one additional success under shadow to 21 under blur. Under blur, SmolVLA improves from five to ten successes. It solves only 11 clean trials before editing, leaving fewer opportunities for recovery. The only decrease occurs on translated LIBERO-90 images, where SmolVLA falls from 14 successes to eight. Here the original policy already solves more trials with translated images than with clean ones.

On Meta-World, the net increase under both shadow and occlusion is six successes in 52 trials (\pp{11.5} per condition). Both CIs include zero (Table~\ref{tab:bycondition}). On clean images, the occlusion edit loses five successes and gains two. The shadow edit leaves the total unchanged at 24 of 52.

\subsection{Recovery and retention of existing capabilities}\label{sec:retention}

The unchanged total for the Meta-World shadow edit masks a change in behavior. Of the 24 initial states where the original policy succeeds on clean images, the edit retains 18. Six gains elsewhere offset the six losses. To see whether protecting the projection outputs helps preserve individual successes, we remove only the protection term \(2\norm{KD^\top}^2\) from Eq.~\eqref{eq:objective}. The calibration pairs and the ridge penalty \(\lambda\norm{D}^2\) stay fixed.

Without protection, the shadow edit retains only nine of the 24 original clean successes on Meta-World. It gains one new success, for a total of ten. Under shadow, successes also fall, from 14 to 12.

For X-VLA, removing protection reduces successes from 21 to 18 under blur and from 32 to 28 on clean images. Under translation, removing protection raises successes from 15 to 29 but lowers clean successes from 32 to 10. For SmolVLA, it adds one success under translation (eight to nine) and costs five on clean images (11 to six). Both edits fall short of the original 14 successes under translation.

Table~\ref{tab:bycondition} reports a post hoc comparison of the clean successes each edit retains. On perturbed images, adding protection improves success in four settings, leaves it unchanged in two and lowers it in two (Table~\ref{tab:heldout}).

\takeaway{The protection term preserves more of the original policy's successes on clean images in seven of eight settings and the same number in the eighth. In two of those seven, the gain in retention comes at a cost on perturbed images.}
\begin{figure}[htbp]
\centering
\input{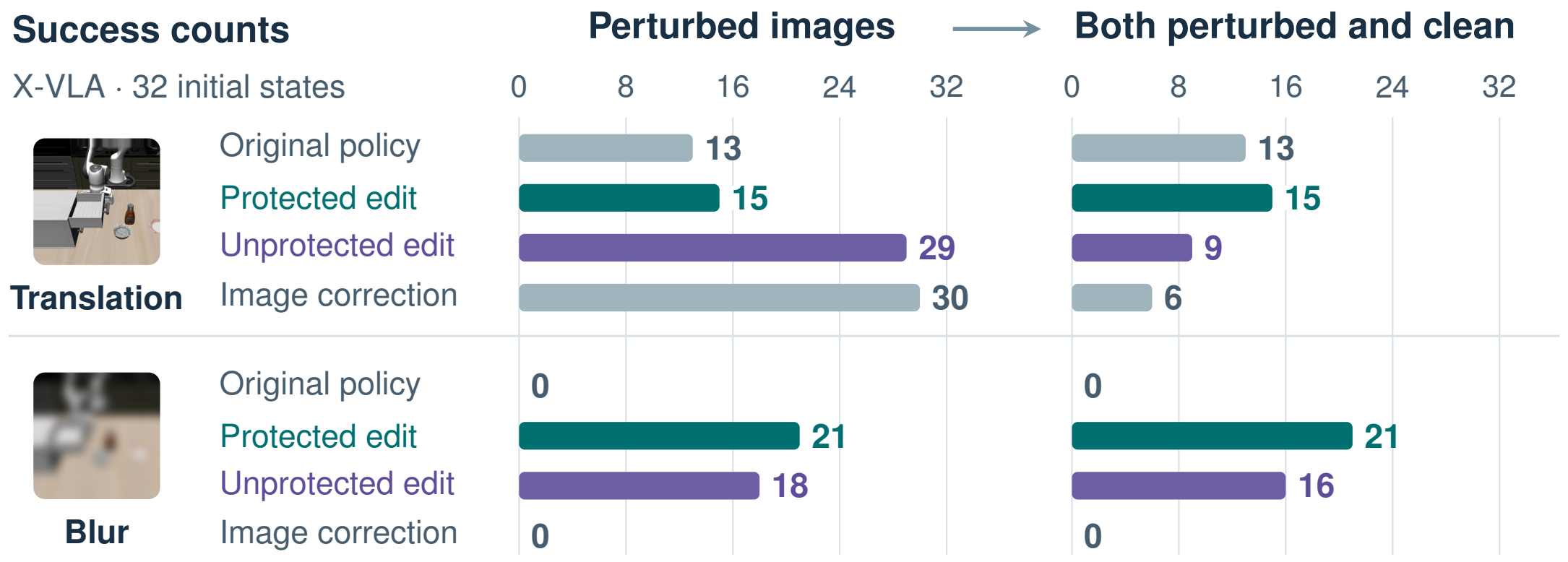}
\caption{Requiring success on both clean and translated images reverses the ranking of the two weight edits. We fit edits and image corrections separately for translation and blur. For each method, we test X-VLA from 32 initial states across 16 LIBERO-90 tasks outside the calibration set. The left bar counts successes under the perturbation. The right bar counts how many of those states also yield success on clean images.}\label{fig:retention}
\end{figure}

\lead{Correcting the input}
Each clean image in a calibration pair also provides a target for correcting the perturbed image directly. For blur, we fit a spatial filter that predicts clean pixel values from neighboring pixels. For other changes, we estimate the image displacement and fit a linear adjustment with an offset to pixel intensities. Like the weight edit, the correction stays active on clean images.

For X-VLA, the spatial filter recovers none of the successes lost to blur. Under translation, image correction solves 30 of 32 trials, the highest count of any method we test. On clean images it solves only six.

\lead{Success in both conditions}
For X-VLA, requiring success from the same initial state on both clean and translated images reverses the ranking of the two edits (Figure~\ref{fig:retention}). Without protection, X-VLA succeeds from 29 states under translation and from only nine of those on clean images. With protection, it succeeds from 15 states under translation and from all 15 on clean images. The original policy succeeds in both conditions from 13 states and image correction from six. Under blur, the protected edit succeeds in both conditions from 21 states, compared with 16 without protection.

\subsection{One policy across visual changes}\label{sec:source}

In Section~\ref{sec:heldout}, we select a policy for a known visual change. Here we compare that strategy with a single policy that handles several changes. Both approaches use identical calibration images and receive the same task instruction. Only the first requires us to identify the change before each trial.

\lead{A common test for both approaches}
We calibrate both approaches on eight source tasks per benchmark. The 32 LIBERO-90 tasks and 16 Meta-World tasks that supply images in Section~\ref{sec:joint} now serve only as test tasks. Table~\ref{tab:source} compares both approaches on identical trials. The task split differs from Table~\ref{tab:heldout}, so comparisons across tables cannot isolate the effect of knowing the visual change.

Each source task supplies eight clean frames. For X-VLA, applying blur, shadow and occlusion to frames from the four LIBERO suites gives 192 pairs. For SmolVLA, eight of the 18 additional Meta-World tasks in Section~\ref{sec:joint} supply 128 pairs under shadow and occlusion. We group Meta-World tasks by name and exclude families present in the test set. For example, all door tasks belong to one family.

\begin{table}[htbp]
\tableinputs
\centering\small
\setlength{\tabcolsep}{3.1pt}
\caption{Transfer from eight source tasks per benchmark. The shared edit uses one set of weights across tasks and visual changes. The total counts only perturbed trials. Dashes mark untested conditions.}\label{tab:source}
\begin{tabular*}{\linewidth}{@{\extracolsep{\fill}}lrrrrrr@{}}
\toprule
Approach & Policies & Blur & Shadow & Occlusion & Total & Clean\\\midrule
\multicolumn{7}{l}{\emph{X-VLA on LIBERO-90}}\\
Original policy & 1 & 8/64 & 61/64 & 61/64 & 130/192 & 62/64 \\
One per change & 3 & 23/64 & 60/64 & 60/64 & 143/192 & \textemdash \\
One shared edit & 1 & 25/64 & 62/64 & 59/64 & 146/192 & 61/64 \\
\addlinespace[3pt]
\multicolumn{7}{l}{\emph{SmolVLA on Meta-World}}\\
Original policy & 1 & \textemdash & 5/48 & 15/48 & 20/96 & 31/48 \\
One per change & 2 & \textemdash & 10/48 & 14/48 & 24/96 & \textemdash \\
One shared edit & 1 & \textemdash & 10/48 & 13/48 & 23/96 & 24/48 \\

\bottomrule
\end{tabular*}
\end{table}

\lead{Sharing an edit across changes}
X-VLA solves 146 of 192 perturbed trials with one policy and 143 with three (\pp{+1.6}). SmolVLA solves 23 of 96 with one policy and 24 with two (\pp{-1.0}). Neither comparison shows a clear benefit from selecting a policy for each change.

\lead{Transfer to new tasks under blur}
The shared edit raises X-VLA's successes from 130 to 146 of 192 trials, a gain of \pp{8.3}. Blur alone accounts for 17 additional successes. Successes rise from 61 to 62 under shadow and fall from 61 to 59 under occlusion. On clean images they fall from 62 to 61 of 64.

\begin{figure}[!ht]
\centering
\begin{tikzpicture}[ws,scale=.80,transform shape]
  \path[use as bounding box] (0,0) rectangle (404,64);
  \node[ws section,anchor=west] at (0,58){Recovered by};
  \foreach \x/\col/\desc in {91/wsAmber/Source edit only,181/wsSea/Both edits,249/wsIris/Joint edit only,331/wsRule/Neither edit}{
    \fill[\col,rounded corners=1.4pt] (\x,54.5) rectangle ++(7,7);
    \node[anchor=west,font=\adFont{8.7}] at (\x+11,58){\desc};}
  \newcommand{\wsRecovery}[6]{%
    \if X#1\def\yy{36}\def\policy{X-VLA}\def\perturb{Blur}%
    \else\def\yy{11}\def\policy{SmolVLA}\def\perturb{Shadow or occlusion}\fi
    \node[anchor=west,ws section] at (0,\yy+5){\policy};
    \node[anchor=west,ws label] at (0,\yy-5.5){\perturb};
    \begin{scope}[shift={(91,\yy)}]
      \path[clip,rounded corners=2.6pt] (0,-8) rectangle ({5.2*#2},8);
      \foreach \start/\n/\col/\fc in {0/#4/wsAmber/white,#4/#3/wsSea/white,
               #4+#3/#5/wsIris/white,#4+#3+#5/#6/wsRule/wsInk}{
        \fill[\col] ({5.2*(\start)},-8) rectangle ({5.2*(\start+\n)},8);
        \node[text=\fc,font=\adFont{8.5}\bfseries] at ({5.2*(\start+.5*\n)},0){\n};}
    \end{scope}
    \node[anchor=west,ws label] at ({95+5.2*#2},\yy){\(n=#2\)};}
  \input{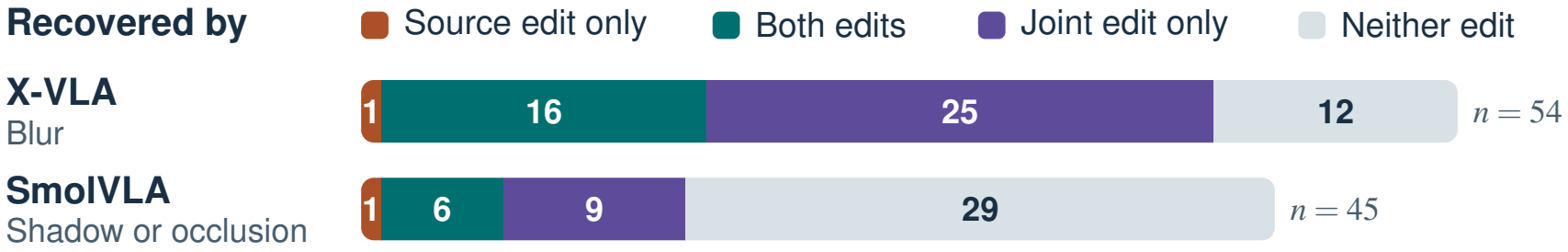}
\end{tikzpicture}%
\caption{Overlap in recoveries across the same trials. Each bar counts successes the original policy loses under perturbation. We compare the shared edit from other tasks (source) with the joint edit from the test tasks. This post hoc comparison counts shadow and occlusion separately.}\label{fig:overlap}
\end{figure}

\lead{Overlap in recoveries}
The shared source edit restores 17 of the 54 successes that X-VLA loses to blur. The joint edit in Table~\ref{tab:deployment} restores 16 of those 17 and 25 more (Figure~\ref{fig:overlap}). On Meta-World, the joint edit restores six of the seven successes that the source edit recovers. The joint edit also uses more image pairs and, for X-VLA, fewer types of perturbation. We cannot isolate the effect of access to test tasks.

\lead{Cost on clean images}
On Meta-World, the shared edit raises SmolVLA's successes from 20 to 23 of 96 perturbed trials (\pp{+3.1}). The CI spans both losses and gains (Table~\ref{tab:intervals}). On clean images, it loses ten successes and gains three, leaving 24 of 48. Averaging the correction over the same images gives 21 perturbed and 32 clean successes (Appendix~\ref{sec:matches}).

\setlength{\parskip}{6.5pt plus .5pt minus .5pt}
\section{Discussion}\label{sec:discussion}

\lead{Efficiency through reuse}
Reusing the program saves design work. Under camera rotation, one program computes twelve task-specific updates without further input from the LLM. Each task still supplies calibration images. Reusing the update itself can also reduce data collection. For blur, we use the same 256 image pairs to compute either 32 separate updates or one joint update for X-VLA. The joint update improves performance on 13 of 16 additional tasks without further calibration (Table~\ref{tab:bycondition}).

\lead{Stability of existing skills}
We assess one aspect of stability by checking whether the robot still succeeds from the same initial states on clean images. Compared with an edit that omits the protection term, the full edit retains more of these successes in seven of eight settings. In two of those seven, protection also reduces success on perturbed images (Section~\ref{sec:retention}). Each edit starts from the original checkpoint, so stability over a sequence of edits remains an open question.

\lead{Limits of joint editing}
Two tasks may require different corrections for nearly identical visual features. Fitting both can require a large change to the shared projection, which Eq.~\eqref{eq:objective} penalizes. Such conflicts may help explain why joint editing trails separate edits on Meta-World. We can test this explanation by holding the visual change fixed and checking whether tasks with larger increases in correction error under joint editing also lose more successes.

\lead{WSP and fine-tuning}
Collecting demonstrations on a physical robot can be costly when each trial requires expert teleoperation~\citep{smol}. The program computes updates from paired images without expert action labels or backpropagation. We do not measure total cost relative to fine-tuning. A fair comparison needs to account for how many tasks share the cost of developing the program and collecting images. ALTER~\citep{alter} uses WSP after fine-tuning to reduce forgetting. To test when WSP can replace or complement fine-tuning, we can set the same recovery and retention targets for WSP alone, fine-tuning alone and their combination. We can then compare the operator time, robot time and computation each requires.

\lead{Limitations}
We evaluate one program, so we cannot estimate how often an LLM produces a transferable rule. Both benchmarks test recovery of existing skills in simulation. The program needs clean and perturbed views of the same state during calibration. On a physical robot, motion between recordings can change the target for the edit.

\section{Conclusion}\label{sec:conclusion}

Cross-task transfer can make Weight Space Programming more efficient in two ways. A reusable rule lets us adapt a VLA policy to a new task without asking the LLM to design another edit. When the update itself transfers, the new task can also benefit without supplying calibration images. Neither form of transfer guarantees that the robot retains its existing skills.

A practical goal for efficient and stable robot learning is to recover performance across tasks with as few new observations as possible while preserving existing skills. Given a fixed image budget, we can sample more states of a familiar task or include a new task. We can compare the resulting policies on other tasks by tracking which successes each edit restores and which it preserves.

\clearpage
\setlength{\parskip}{4.5pt plus .5pt minus .5pt}
\begingroup\small\raggedright
\setlength{\bibsep}{6pt}
\urlstyle{same}
\bibliographystyle{unsrtnat}
\bibliography{references}
\endgroup

\clearpage
\appendix
\section*{\Large Appendix}
{\small
\begin{tabular*}{\linewidth}{@{}l@{\extracolsep{\fill}}r@{}}
\hyperref[sec:matches]{A\quad Controls for the calibration signal} & \pageref{sec:matches}\\
\hyperref[sec:intervals]{B\quad Additional results on generalization and retention} & \pageref{sec:intervals}\\
\hyperref[sec:program-design]{C\quad Development and selection of the editing program} & \pageref{sec:program-design}\\
\hyperref[sec:implementation]{D\quad Implementation and evaluation details} & \pageref{sec:implementation}
\end{tabular*}\par}
\section{Controls for the calibration signal}\label{sec:matches}

Section~\ref{sec:joint} compares a correction for each frame with a single correction across frames. To see why this distinction matters, consider the robot reaching for a half-open drawer. A \emph{match} pairs clean and perturbed images of the same state. Shuffling the clean images breaks these matches~\citep{crossview}. For example, a frame of the half-open drawer may receive a target for a closed drawer. A comparison with shuffled pairs therefore combines the benefit of correct matches with the cost of misleading targets.

\begin{figure}[htbp]
\centering
\input{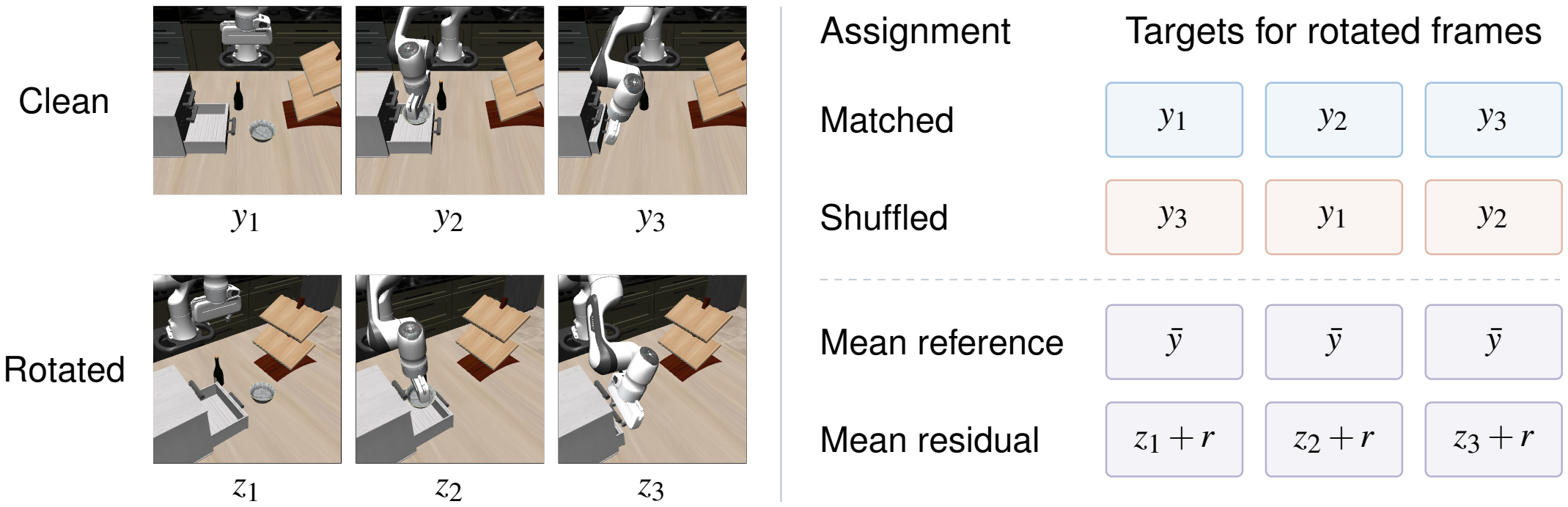}
\caption{Targets for the same three perturbed frames. Each column on the left shows one state from a LIBERO trajectory, viewed by the original camera and after a \(35^\circ\) rotation. On the right, \(y_i\) and \(z_i\) denote the clean and perturbed outputs at one token position. The mean reference gives every frame the same target. The mean residual adds the same change \(r=\bar y-\bar z\) to each frame's own output.}\label{fig:targets}
\end{figure}

We keep the images, reference tokens and regularization fixed and vary the target outputs. Figure~\ref{fig:targets} shows two ways to use the same images without knowing the matches. The first gives every frame a common target. The second applies a common correction to each frame's own output.

\subsection{Averaging over possible matches}

We write \(P=\Delta(Y-Z)\) for the edit using the true matches. For the first control, we average the edits the program would compute under all possible assignments of clean frames to perturbed frames. We permute whole frames within a task and perturbation, keeping the tokens of each frame together. Each camera angle forms a separate group. Under a uniform permutation, each perturbed frame receives every clean frame in its group equally often.

Let \(Y_\pi\) denote the clean outputs after permutation \(\pi\). Let \(\bar Y\) replace each frame by the group mean, computed separately at each token position. Since \(H\) stays fixed, Eq.~\eqref{eq:solve} is linear in the requested correction \(R\). We can therefore average the targets first and solve the regression once. This gives the \emph{mean reference} edit
\begin{equation}
 M=\mathbb{E}_{\pi}\big[\Delta(Y_\pi-Z)\big]=\Delta(\bar Y-Z).
 \label{eq:mean}
\end{equation}
This edit also minimizes the expected squared loss under a uniform assignment. For any fixed prediction, averaging the loss over targets gives the loss to their mean plus their variance. The variance is independent of the weights.

Averaging edits and averaging success rates answer different questions. Running the policy with \(W+M\) tells us how well it acts when the program averages over assignments. Running separately fitted policies tells us what happens when the program commits to a particular assignment. The mapping from weights to actions is nonlinear, so the two averages can differ.

\newpage
\subsection{Preserving variation across frames}

The mean reference assigns the same target to an open drawer and a closed drawer. Even when every clean image is identical to its perturbed counterpart, the matched edit leaves the weights unchanged (\(P=0\)), while the mean reference can change them. An advantage over the mean reference could therefore come from preserving differences between frames.

We construct a second control that keeps these differences in the targets. We subtract the mean perturbed output \(\bar Z\) from the mean clean output \(\bar Y\) and request this change for every frame in the group. The resulting \emph{mean residual} edit is
\begin{equation}
 C_0=\Delta(\bar Y-\bar Z), \qquad
 \text{target output}=Z+(\bar Y-\bar Z).
 \label{eq:residual}
\end{equation}
Within each group, the targets preserve the difference between any two perturbed outputs. The fitted projection may only approximate these targets. Both controls use image sets that cover the same states. Their performance on independently collected images remains an open question.

\lead{The part of the update that varies with state}
For any matrix \(A\) of stacked tokens, write \(\widetilde A=A-\bar A\). Subtracting the fits in Eq.~\eqref{eq:solve} gives
\begin{align}
 (C_0-M)^\top &= H^{-1}\widetilde X^\top \widetilde Z/q, \label{eq:restore}\\
 (P-C_0)^\top &= H^{-1}\widetilde X^\top(\widetilde Y-\widetilde Z)/q .
 \label{eq:extra}
\end{align}
The centered outputs sum to zero at each position within a group, so replacing \(X\) by \(\widetilde X\) in these products leaves them unchanged. Equation~\eqref{eq:restore} restores the variation that the mean reference removes from the targets. Equation~\eqref{eq:extra} then adjusts for how the required correction varies across states. If the perturbation adds the same output offset to every frame at a given position, \(P=C_0\). The two edits can differ when the offset depends on the state.

With identical clean and perturbed images, Eq.~\eqref{eq:extra} gives \(P=C_0=0\). In a check on eight LIBERO tasks with two clean starts each, the unedited SmolVLA solves 13 of 16 trials. The mean reference loses one success and gains two. Thus even without a visual change, averaging the targets can alter behavior.

\lead{Numerical check}
These identities hold in exact arithmetic. For rotation (\(q=1\)), we independently compute \((P-M)^\top\) as \(H^{-1}\widetilde X^\top\widetilde Y\) and compare it with the difference of the two fitted updates. Relative to the Frobenius norm of the centered product, the maximum discrepancy is \(1.14\times10^{-4}\) after the single-precision solve and \(5.73\times10^{-4}\) after storing the updates in half precision.

\subsection{Camera rotation with fixed calibration images}\label{sec:calrot}

We reuse the 767 pairs from Section~\ref{sec:design} and test SmolVLA from three other starts per task at all four angles and at the original viewpoint. Our primary comparison uses the matched edit and the average success rate of two independent shuffles within each task and angle. By chance, the shuffles keep 62 and 49 of the true matches. We sample from all twelve tasks as one group, then resample starts within tasks. We keep all angles together and the assignments fixed.

\begin{table}[!htbp]
\tableinputs
\centering\small
\caption{SmolVLA under camera rotation. Each row uses the same 144 rotated trials and 36 clean trials. Of the 83 rotated trials the original policy solves, \emph{kept} and \emph{lost} count outcomes after editing. \emph{Gained} counts successes on the other 61 trials.}\label{tab:rotation}
\begin{tabular*}{\linewidth}{@{\extracolsep{\fill}}lrrrrr@{}}
\toprule
&\multicolumn{4}{c}{Rotated view}&Clean view\\
\cmidrule(lr){2-5}\cmidrule(l){6-6}
Calibration target & Kept & Lost & Gained & Solved /144 & Solved /36\\\midrule
Original policy & 83 & 0 & 0 & 83 & 30 \\
Shuffle 1 & 55 & 28 & 28 & 83 & 31 \\
Shuffle 2 & 56 & 27 & 34 & 90 & 32 \\
Mean reference & 64 & 19 & 37 & 101 & 31 \\
Matched & 76 & 7 & 41 & 117 & 32 \\

\bottomrule
\end{tabular*}
\end{table}

\newpage
\setlength{\parskip}{6.5pt plus .5pt minus .5pt}
\renewcommand{\arraystretch}{1.28}
\lead{Matching, shuffling and the mean reference}
The matched policy solves 117 trials, compared with 83 and 90 under the two shuffled assignments (Table~\ref{tab:rotation}). Its success rate exceeds the average of the two shuffled policies by \pp{21.2} (Table~\ref{tab:intervals}). The mean reference solves 101 trials without individual matches. Matching exceeds the mean reference by \pp{11.1}, and the mean reference exceeds the average of the two shuffled policies by \pp{10.1}. The drop below the mean reference accounts for nearly half of the gap between matching and shuffling.

\lead{Retention under rotation}
Of the 83 trials that the original policy solves under rotation, the matched edit retains 76 and the mean reference retains 64. Of the remaining 61 trials, the matched edit solves 41 and the mean reference solves 37. Retention accounts for 12 of the 16 extra successes.

The gap is sensitive to the evaluation setting. In a separate test with a SmolVLA checkpoint trained on LIBERO-90, we fit each of ten tasks at \(+35^\circ\) using 16 pairs. With two test starts per task, both the matched edit and one shuffled edit solve 7 of 20 trials. The unedited policy solves only six clean trials. The tasks, checkpoint and replanning interval all change in this test.

\subsection{Calibration controls for separate and shared edits}

We use the same initial states and edits as in Tables~\ref{tab:deployment} and~\ref{tab:source}. We compare the task-specific edits with the two controls in Eqs.~\eqref{eq:mean} and~\eqref{eq:residual}. For the source edits that pool all perturbations, we compare the full program with the mean residual, computed separately for each source task and perturbation. In both cases, the controls use the same images as the full program.

\begin{table}[htbp]
\tableinputs
\centering\small
\caption{Task-specific edits. Counts are successes out of \(n\) trials. Differences compare the matched edit with the mean residual. Positive values favor matching. On Meta-World we test the shadow and occlusion edits separately on the same 48 clean starts, counting the 31 original successes twice. The dash marks an untested condition.}\label{tab:local}
\setlength{\tabcolsep}{2.6pt}
\begin{tabular*}{\linewidth}{@{\extracolsep{\fill}}lrrrrrrr@{}}
\toprule
Condition & \(n\) & Original & Mean ref. & Mean resid. & Matched & Diff. (pp) & 95\% CI (pp)\\\midrule
\multicolumn{8}{l}{\emph{X-VLA on LIBERO-90}}\\
Blur & 64 & 8 & 32 & 35 & 44 & \(+14.1\) & \([3.1,26.6]\) \\
Clean & 64 & 62 & \textemdash & 62 & 62 & \(0.0\) & \([0.0,0.0]\) \\
\addlinespace[3pt]
\multicolumn{8}{l}{\emph{SmolVLA on Meta-World}}\\
Shadow and occlusion & 96 & 20 & 35 & 35 & 46 & \(+11.5\) & \([4.2,20.8]\) \\
Clean & 96 & 62 & \textemdash & 60 & 58 & \(-2.1\) & \([-7.3,2.1]\) \\

\bottomrule
\end{tabular*}
\end{table}

\lead{Task-specific edits with matched images}
Under blur, X-VLA solves 44 of 64 trials with correct matches, 35 with the mean residual and 32 with the mean reference (Table~\ref{tab:local}). The matched edit gains \pp{14.1} over the mean residual. The matched and mean residual edits both retain all 62 clean successes. On Meta-World, matching yields 11 more successes than the mean residual across 96 perturbed trials, a gain of \pp{11.5}. The net gains are seven trials under shadow and four under occlusion.

\lead{Retention at equal success rates}
On Meta-World, each control solves 35 perturbed trials. Of the 20 trials the original policy solves, the mean reference loses seven and the mean residual loses two. The mean reference makes up the difference by solving five more of the original failures. The matched policy retains 19 of the 20 successes and solves 27 of the original failures.

\lead{A second set of Meta-World tasks}
An earlier evaluation on 18 other tasks uses three starts per task under both shadow and occlusion. The original policy solves 4 of 108 perturbed trials, the matched edit solves three and the mean reference solves two. Matching recovers only one of 24 successes lost to the perturbations and loses three of the four that survive.

\clearpage
\begin{table}[htbp]
\tableinputs
\centering\small
\caption{Source edits fitted across perturbations. Each method uses the same weights in all rows of its block. The rows labeled \emph{All perturbations} combine the individual conditions above them. Differences compare the matched edit with the mean residual. Positive values favor matching.}\label{tab:shared}
\setlength{\tabcolsep}{2.6pt}
\begin{tabular*}{\linewidth}{@{\extracolsep{\fill}}lrrrrrr@{}}
\toprule
Condition & \(n\) & Original & Mean residual & Matched & Diff. (pp) & 95\% CI (pp)\\\midrule
\multicolumn{7}{l}{\emph{X-VLA on LIBERO-90}}\\
Blur & 64 & 8 & 17 & 25 & \(+12.5\) & \([3.1,23.4]\) \\
Shadow & 64 & 61 & 61 & 62 & \(+1.6\) & \([0.0,4.7]\) \\
Occlusion & 64 & 61 & 59 & 59 & \(0.0\) & \([-4.7,4.7]\) \\
All perturbations & 192 & 130 & 137 & 146 & \(+4.7\) & \([1.0,8.9]\) \\
Clean & 64 & 62 & 63 & 61 & \(-3.1\) & \([-7.8,0.0]\) \\
\addlinespace[3pt]
\multicolumn{7}{l}{\emph{SmolVLA on Meta-World}}\\
Shadow & 48 & 5 & 8 & 10 & \(+4.2\) & \([-4.2,12.5]\) \\
Occlusion & 48 & 15 & 13 & 13 & \(0.0\) & \([-10.4,12.5]\) \\
All perturbations & 96 & 20 & 21 & 23 & \(+2.1\) & \([-4.2,8.3]\) \\
Clean & 48 & 31 & 32 & 24 & \(-16.7\) & \([-33.3,-2.1]\) \\

\bottomrule
\end{tabular*}
\end{table}

\lead{Source edits on LIBERO-90}
Across 192 perturbed trials, 11 favor the matched edit and two favor the mean residual (Table~\ref{tab:shared}). Eight of the nine additional successes come from blur. The matched policy retains all eight successes of the original policy under blur and recovers 17 of the 54 successes lost to blur. The mean residual recovers ten. Matching adds one success over the mean residual under shadow and none under occlusion. The mean residual solves two more clean trials.

\lead{Source edits on Meta-World}
On perturbed images, six trials favor matching and four favor the mean residual, giving 23 successes for matching and 21 for the mean residual. On clean images, all eight trials where the policies disagree favor the mean residual. As a result, the matched policy solves 24 clean trials and the mean residual solves 32. The shortfall for matching on clean images is \pp{16.7} with the source edit and \pp{2.1} with separate edits. The calibration tasks and numbers of images also differ, so this comparison cannot isolate the effect of sharing weights.

\section{Additional results on generalization and retention}\label{sec:intervals}

Table~\ref{tab:intervals} compares policies on the same trials. Under blur, the joint edit for X-VLA solves six more trials than the separate edits, but the confidence interval includes zero. The interval lies below zero for SmolVLA on Meta-World, where the joint edit shares weights across both tasks and visual changes.

\begin{table}[!htbp]
\tableinputs
\centering\small
\setlength{\tabcolsep}{2.3pt}
\renewcommand{\arraystretch}{1.0}
\caption{Paired differences in success rate (policy under test minus reference). \emph{All changes} combines the perturbations in Table~\ref{tab:source}. \emph{Shuffled} averages the two shuffled policies' success rates in Table~\ref{tab:rotation}.}\label{tab:intervals}
\begin{tabular*}{\linewidth}{@{\extracolsep{\fill}}lllllrr@{}}
\toprule
Section & Model & Visual change & Policy under test & Reference & Diff. (pp) & 95\% CI (pp)\\\midrule
\ref{sec:program} & SmolVLA & Rotation & Task-specific & Original & \(+18.1\) & \([8.0,27.4]\) \\
 & SmolVLA & Rotation & Task-specific & Source edit & \(+19.7\) & \([10.1,28.4]\) \\
 & SmolVLA & Rotation & Task-specific & Modified penalties & \(-0.9\) & \([-4.4,2.3]\) \\
\addlinespace[2pt]
\ref{sec:joint} & X-VLA & Blur & Joint & Task-specific & \(+9.4\) & \([-4.7,23.4]\) \\
 & SmolVLA & Shadow, occlusion & Joint & Task-specific & \(-17.7\) & \([-28.1,-8.3]\) \\
\addlinespace[2pt]
\ref{sec:source} & X-VLA & All changes & One shared edit & One per change & \(+1.6\) & \([0.0,3.1]\) \\
 & X-VLA & All changes & One shared edit & Original & \(+8.3\) & \([2.6,14.1]\) \\
 & SmolVLA & All changes & One shared edit & One per change & \(-1.0\) & \([-7.3,5.2]\) \\
 & SmolVLA & All changes & One shared edit & Original & \(+3.1\) & \([-11.5,18.8]\) \\
\addlinespace[2pt]
\ref{sec:calrot} & SmolVLA & Rotation & Matched & Shuffled & \(+21.2\) & \([11.5,30.9]\) \\
 & SmolVLA & Rotation & Matched & Mean reference & \(+11.1\) & \([0.7,22.9]\) \\
 & SmolVLA & Rotation & Mean reference & Shuffled & \(+10.1\) & \([0.7,20.5]\) \\

\bottomrule
\end{tabular*}
\end{table}

\clearpage
\lead{Sensitivity to the Object suite}
Under camera rotation, computing an edit for each task yields 189 more successes than copying the source update (Section~\ref{sec:program}). Three tasks in the Object suite account for 131 of these additional successes. In a post hoc check, we exclude this suite. The task-specific edits then solve 542 of 720 trials and the source edit solves 484. The advantage falls from \pp{19.7} across all twelve tasks to \pp{8.1} on the remaining nine.

\lead{Performance across tasks}
An increase in the overall success rate can come from small gains on many tasks or large gains on a few. Table~\ref{tab:bycondition} breaks down the results in Table~\ref{tab:heldout} by counting how many tasks improve under each visual change. We compare the two policies from the same two initial states per task. They can tie on a task even if they succeed from different states. The settings within each benchmark share tasks and initial states, so the comparisons are not independent.

\begin{table}[!ht]
\tableinputs
\centering\small
\setlength{\tabcolsep}{2.2pt}\renewcommand{\arraystretch}{1.48}
\caption{Transfer to tasks outside the calibration set. For perturbed images, we report the change in success rate from the original policy to the protected edit. We count tasks where the number of successes rises, stays the same or falls. \emph{Recovered} gives the fraction of successes lost to the perturbation that the edit restores. The last two columns show how many original successes on clean images each edit preserves.}\label{tab:bycondition}
\begin{tabular*}{\linewidth}{@{\extracolsep{\fill}}lrrrrrrrr@{}}
\toprule
&\multicolumn{2}{c}{Perturbed images}&\multicolumn{3}{c}{Tasks}& &\multicolumn{2}{c}{Clean successes retained}\\
\cmidrule(lr){2-3}\cmidrule(lr){4-6}\cmidrule(l){8-9}
Change & Diff. (pp) & 95\% CI (pp) & More & Tied & Fewer & Recovered & \shortstack[r]{With\\protection} & \shortstack[r]{Without\\protection}\\\midrule
\multicolumn{9}{l}{\emph{X-VLA on LIBERO-90 (16 tasks, 32 trials)}}\\
Blur & \(+65.6\) & \([46.9,84.4]\) & 13 & 3 & 0 & 21/32 & 32/32 & 28/32 \\
Shadow & \(+3.1\) & \([-6.2,12.5]\) & 2 & 13 & 1 & 2/2 & 32/32 & 32/32 \\
Translation & \(+6.2\) & \([-6.2,18.8]\) & 3 & 12 & 1 & 3/19 & 32/32 & 10/32 \\
\addlinespace[3pt]
\multicolumn{9}{l}{\emph{SmolVLA on LIBERO-90 (16 tasks, 32 trials)}}\\
Blur & \(+15.6\) & \([-3.1,37.5]\) & 5 & 9 & 2 & 3/8 & 8/11 & 2/11 \\
Shadow & \(+6.2\) & \([-6.2,18.8]\) & 3 & 12 & 1 & 1/4 & 8/11 & 2/11 \\
Translation & \(-18.8\) & \([-34.4,-3.1]\) & 1 & 8 & 7 & 0/4 & 10/11 & 4/11 \\
\addlinespace[3pt]
\multicolumn{9}{l}{\emph{SmolVLA on Meta-World (26 tasks, 52 trials)}}\\
Shadow & \(+11.5\) & \([-1.9,25.0]\) & 6 & 18 & 2 & 6/18 & 18/24 & 9/24 \\
Occlusion & \(+11.5\) & \([-1.9,26.9]\) & 7 & 16 & 3 & 8/18 & 19/24 & 13/24 \\

\bottomrule
\end{tabular*}
\end{table}

\lead{Opportunities for recovery}
The X-VLA edit improves performance on 13 of 16 tasks under blur and only two under shadow. The difference partly reflects how often each perturbation disrupts the original policy. Blur eliminates all 32 clean successes, of which the edit restores 21. Shadow eliminates only two. The edit restores both but loses one of the other 30, leaving a net gain of one.

\lead{Gains and recoveries}
On LIBERO-90, SmolVLA succeeds in five trials under blur before editing and ten afterward. The edited policy succeeds in seven trials that the original policy fails, but it also loses two of the original five successes. Only three of the seven gains count as recoveries. In the other four trials, the original policy fails even with a clear view.

\lead{Retention on clean images}
On LIBERO-90, the SmolVLA edit for translation preserves ten of the eleven original clean successes with protection and only four without it. On translated images, however, the protected edit reduces successes from 14 to eight. Success counts fall on seven tasks, stay the same on eight and rise on one.

\clearpage
\section{Development and selection of the editing program}\label{sec:program-design}

The LLM receives guidance on possible editing strategies, but the instructions leave the choice of layer and objective open. Here we describe how the program in Section~\ref{sec:edit} takes shape and which parts we adapt for the transfer experiments.

\lead{Instructions and available information}
We ask GPT-6.3-Astra to improve SmolVLA on two camera views for each of three LIBERO tasks while preserving performance on four other tasks. The editor can inspect the model, record activations, change weights and evaluate candidates in the simulator. It has access to trial outcomes and paired observations, including the actions the original policy predicts from each view. We prohibit gradient training and new demonstrations.

Two excerpts from the English instructions specify the editor's role and the tools it can use.
\begin{quote}\small
“State where the perturbation's effect enters and where you will write.”

“Closed-form linear algebra on recorded activations (least squares, ridge, SVD, mean differences) is allowed.”
\end{quote}

The instructions include a regularized least-squares example that adjusts a feedforward layer to make two wordings of an instruction elicit similar responses. They list the visual connector among the layers the editor can change and suggest using actions from the clean view as targets. The editor chooses to match the two views at the output of the visual connector, before the policy predicts any actions.

\lead{Selection of the program}
In three of the six sessions the editor receives additional practice tasks. The first session uses only the main instructions. We review the development logs and select the first available candidate from that session before testing transfer. The editor's final submission differs from this candidate. All transfer results concern this one candidate, so they give no estimate of variation across editing sessions.

\lead{The editor's computation}
The editor selects the projection, the inputs to protect and the penalty coefficients. Its program pools 158 image pairs from the three development tasks to compute a single update. The steps below use the notation of Section~\ref{sec:edit}.
\begin{enumerate}
\item Record the input to the visual projection at every token position. Stack the features of the shifted views in \(X\) and their clean counterparts in \(C\), in the same order.
\item Set \(R=(C-X)W^\top\). Each row specifies the change in output needed to match the clean view.
\item Form \(K\) from \(C\), the wrist features of the paired observations and the features from both cameras in 54 additional reference observations.
\item Pool the row norms of \(X\) and the additional scene features. Set \(\lambda\) to the square of their median. For an even count, use the smaller of the two middle values.
\item Solve \((X^\top X + 2K^\top K + \lambda I_d)\Delta^\top=X^\top R\) in single precision by Cholesky factorization. Store the update in half precision.
\end{enumerate}

\lead{Reproduction and extensions}
We extract features again from the original observations. Our implementation reproduces every entry of the candidate's stored half-precision update. For the transfer experiments, we vary which tasks supply images, allow several perturbations per frame and implement the rule for X-VLA's image projection. We also design the comparisons with alternative targets, image correction and edits without protection.

\clearpage
\setlength{\parskip}{4.5pt plus .5pt minus .5pt}
\renewcommand{\arraystretch}{1.12}
\section{Implementation and evaluation details}\label{sec:implementation}

\lead{Checkpoints and action execution}
A policy can replan before it finishes a predicted sequence. For example, SmolVLA on LIBERO-90 predicts ten actions, executes five and uses a new observation to plan again. Table~\ref{tab:checkpoints} gives the number of actions each policy predicts and executes.

\begin{table}[!ht]
\tableinputs
\centering\small
\setlength{\tabcolsep}{2pt}
\caption{Policy settings and image sizes before preprocessing. Each revision links to the checkpoint. For rotation, the step limits are 280 for Spatial and Object, 300 for Goal and 520 for Long.}\label{tab:checkpoints}
\begin{tabular*}{\linewidth}{@{\extracolsep{\fill}}llrrrr@{}}
\toprule
& & &\multicolumn{2}{c}{Actions per plan}&\\
\cmidrule(lr){4-5}
Checkpoint & Revision & Image size & Predicted & Executed & Step limit\\\midrule
SmolVLA (LIBERO) & \href{https://huggingface.co/lerobot/smolvla_libero/tree/1611e7bf8e0769ca05e39c7604fdee32a96dd82d}{\texttt{1611e7bf}} & \(256\times256\) & 50 & 10 & By suite \\
SmolVLA (LIBERO-90) & \href{https://huggingface.co/asdl-unist/smolvla_base-phase_libero-90_vlm_excluded/tree/3d26897f47c06b671b9c4060665b1fa2c9f02639}{\texttt{3d26897f}} & \(256\times256\) & 10 & 5 & 400 \\
X-VLA (LIBERO-90) & \href{https://huggingface.co/lerobot/xvla-libero/tree/8e6aeef01f634f5d3b5be4340328f19cc2c25a65}{\texttt{8e6aeef0}} & \(256\times256\) & 30 & 30 & 400 \\
SmolVLA (Meta-World) & \href{https://huggingface.co/lerobot/smolvla_metaworld/tree/8d82bdf3487776404e5e863f585c9d5210b96d14}{\texttt{8d82bdf3}} & \(480\times480\) & 50 & 50 & 400 \\

\bottomrule
\end{tabular*}
\end{table}

\lead{Camera rotation}
We use policy noise seed 0 for calibration. In Section~\ref{sec:program}, we run each policy twice from each of ten test states per task, with noise seeds 17 and 29. In Appendix~\ref{sec:calrot}, we use three new states per task and pair them in order with noise seeds 313, 419 and 557.

\lead{Fixed camera}
On LIBERO-90, we sample eight frames at evenly spaced planning steps in each calibration trajectory. We use policy noise seed 59011 for the 32 tasks in Section~\ref{sec:joint} and 9319 for the eight LIBERO source tasks in Section~\ref{sec:source}. On Meta-World, we sample every eighth step from step 0 through step 56 or until the episode ends. With environment seed 601 and noise seed 59011, the 16 tasks supply 125 pairs per change. Each group of eight source tasks supplies 64 pairs per change. Table~\ref{tab:seeds} lists the evaluation seeds.

\begin{table}[!ht]
\tableinputs
\centering\small
\setlength{\tabcolsep}{2pt}
\caption{Fixed-camera evaluation. Each noise seed corresponds to one initial state per task, in the order shown. For LIBERO, state indices vary by task and appear in the accompanying split files. For Meta-World, the environment seed determines the initial state.}\label{tab:seeds}
\begin{tabular*}{\linewidth}{@{\extracolsep{\fill}}llrll@{}}
\toprule
Section & Benchmark & Tasks & Initial states & Policy noise seeds\\\midrule
\ref{sec:split} & LIBERO & 8 & By task & 53101, 53107 \\
\ref{sec:joint}, \ref{sec:source} & LIBERO-90 & 32 & By task & 64101, 64109 \\
\ref{sec:heldout}, \ref{sec:retention} & LIBERO-90 & 16 & By task & 75101, 75113 \\
\addlinespace[2pt]
\ref{sec:joint}, \ref{sec:source} & Meta-World & 16 & 641, 647, 653 & 64101, 64109, 64123 \\
\ref{sec:joint} & Meta-World & 18 & 607, 613, 617 & 59101, 59107, 59113 \\
\ref{sec:joint} follow-up & Meta-World & 16 & 691, 697, 701, 709, 719, 727 & 69101, 69109, 69121, 69133, 69149, 69157 \\
\ref{sec:heldout}, \ref{sec:retention} & Meta-World & 26 & 911, 919 & 75101, 75113 \\

\bottomrule
\end{tabular*}
\end{table}

\lead{Image correction under blur}
For both models, we add the blur controls in Table~\ref{tab:heldout} after examining the original results and use the same initial states. A single spatial filter serves both policies and all three color channels. For each channel, the filter uses 121 values in a \(37\times37\) window centered on the pixel. The horizontal and vertical offsets each range over \(\{0,\pm1,\pm2,\pm4,\pm9,\pm18\}\) pixels. We reflect the image at the boundaries and sample 128 distinct centers per calibration image with seed 7979.

We scale intensities to \([0,1]\) and fit the filter to predict the clean value minus the blurred value at the center. As in Eq.~\eqref{eq:objective}, we penalize changes on clean inputs with coefficient two. We set the ridge coefficient to the median squared norm of the 121-dimensional vectors from blurred images.

\lead{Image correction for other changes}
We convert both images to grayscale and take a central crop of the clean image with half the original height and width. We slide this crop over the perturbed image and choose the offset that maximizes the sum of normalized cross-correlations across pairs. After alignment, we extend border pixels to fill gaps. For each pixel and channel we map intensity \(v\in[0,1]\) to \(v+av+b\). We fit \(a\) and \(b\) across frames by minimizing squared error against the clean values. A penalty of \(a^2+b^2\) favors leaving the pixel unchanged.
\end{document}